\documentclass[10pt]{article} 
\usepackage[preprint]{tmlr}

\usepackage{amsmath,amsfonts,bm}

\def\eqref#1{equation~\ref{#1}}

\def\1{\bm{1}}

\DeclareMathAlphabet{\mathsfit}{\encodingdefault}{\sfdefault}{m}{sl}
\SetMathAlphabet{\mathsfit}{bold}{\encodingdefault}{\sfdefault}{bx}{n}

\usepackage{hyperref}
\usepackage{url}

\usepackage{xcolor}         
\usepackage{amsmath}
\usepackage{amssymb}
\usepackage{mathtools}
\usepackage{appendix}
\usepackage{booktabs}
\usepackage{algorithm,algcompatible}

\title{Student-Aware Distillation for Retrieval-Augmented Generation via Joint Fine-Tuning} 

\author{\name Ruijie Du \email ruijied@uci.edu \\
      \addr Department of Electrical Engineering and Computer Science\\
      University of California, Irvine
      \AND
      \name Yanning Shen \email yannings@uci.edu\\
      \addr Department of Electrical Engineering and Computer Science \\
      University of California, Irvine\\
      }

\def\month{MM}  
\def\year{YYYY} 
\def\openreview{\url{https://openreview.net/forum?id=XXXX}} 

\begin{document}

\maketitle

\begin{abstract}
Retrieval-Augmented Generation (RAG) improves language model generation by incorporating external documents, but most RAG systems rely on large language models (LLM) that are costly to deploy and difficult to fine-tune. 
Knowledge distillation provides a natural way to transfer the capability of a large teacher model to a smaller student model.
However, existing distillation methods mainly focus on the generator and neglect the interaction between retrieval and generation. 
In RAG, a retriever optimized for the teacher may not be optimal for the student, since smaller models can have different reasoning capacity and may require different retrieved evidence.
In this paper, we study student-aware retrieval distillation for RAG, where both the student language model and retriever are trainable.
We propose a joint distillation objective that transfers teacher knowledge while adapting the retriever to better support the student generation process. 
Experiments show that the proposed method outperforms pure distillation, and that models trained on individual datasets can generalize to mixed-source QA settings. Perplexity results also show clear improvements under the proposed objective, indicating that the retriever provides context more compatible with the student generation behavior.

\end{abstract}

\section{Introduction}
Retrieval-Augmented Generation (RAG) has become a widely used paradigm for improving the factuality, adaptability and knowledge coverage of language models (LMs) by incorporating external documents into the generation process \cite{izacard2023atlas}.
Instead of solely relying on knowledge stored in model parameters, a RAG system retrieves relevant evidence from an external corpus and conditions the language model on both the query and the retrieved context \cite{muralidharan2024compact,zhou2025openrag}.
This design has shown strong performance across open-domain question answering \cite{zhou2025openrag,kang2023knowledge,kujanp2025efficient}, knowledge-intensive reasoning \cite{chen-etal-2025-drag,kujanp2025efficient,muralidharan2024compact}, and domain-specific applications \cite{zhang2024raft}.

Modern RAG systems often rely on large language models (LLMs) as generators~\cite{achiam2023gpt, liu2024deepseek,shi-etal-2024-replug,lewis2020retrieval}, which introduces substantial computational and deployment costs.
Large generators require significant memory, inference latency, and serving resources, making them difficult to deploy in resource-constrained environments. Moreover, many powerful LLMs are only accessible through black-box APIs and cannot be directly fine-tuned for downstream applications.
These limitations motivate the use of small language models (SLMs) as efficient alternatives in RAG systems \cite{kang2026distilling,kang2023knowledge}.
However, directly replacing the LLM generator with an SLM is nontrivial. Compared with LLMs, SLMs typically have weaker reasoning ability, smaller context utilization capacity, and different sensitivity to retrieved evidence. As a result, a retrieval strategy that works well for an LLM may not be optimal for an SLM. The student model may require more concise, direct, or differently ranked evidence to generate accurate answers. 

Knowledge distillation provides an approach to transferring the capability of a large teacher model to a smaller student model \cite{kang2026distilling}. In standard LM distillation, the student is trained to imitate the teacher’s output behavior through objectives such as distribution matching, supervised fine-tuning on teacher-generated responses \cite{muralidharan2024compact,izacard2021distilling,zhang2023reaugkd,kang2023knowledge}, or reinforcement learning with teacher-derived feedback \cite{liu2024deepseek}.
While these methods are effective for compressing generative models, they mainly focus on the language model itself and do not explicitly consider the mismatch of retrieval.

We study the problem of distilling RAG systems from a large teacher model to a smaller student model. Unlike conventional distillation methods that focus primarily on the generator, we explicitly consider both the student language model and the student retriever as trainable components. Our goal is to develop a student-aware RAG distillation framework in which the retriever and generator are optimized together so that the retrieved context is useful not only from the teacher’s perspective, but also for the student model’s own generation process.

We propose a unified objective that combines teacher-response distillation, ground-truth supervision, joint retrieval-generation distillation, and retrieval-level distillation. These terms allow the student model to learn from teacher-generated trajectories while also adapting its retriever to provide evidence that supports its own generation.
This formulation explicitly captures the coupling between retrieval and generation, rather than treating retrieval as a fixed preprocessing step.


Our contributions are summarized as follows:
\begin{itemize}
    \item We formulate the problem of student-aware RAG distillation, emphasizing the mismatch between teacher-oriented retrieval and student-oriented generation.
    \item We propose a distillation objective that jointly considers generation distillation, ground-truth supervision, retrieval-aware generation, and retriever distillation.
    \item We evaluate the proposed framework on multiple question-answering datasets and show that student-aware retrieval distillation improves over pure distillation.
\end{itemize}

\section{Relevant Work}
\textbf{Retrieval-Augmented Generation (RAG) for LMs.}
Retrieval-Augmented Generation (RAG) enhances language models by incorporating external knowledge into the generation process \cite{lewis2020retrieval}. Instead of relying only on parametric knowledge stored in model weights, RAG systems first retrieve relevant documents from an external corpus and then condition the generator on the retrieved context.
This strategy has been widely applied to open-domain question answering, knowledge-intensive reasoning, and domain-specific generation tasks \cite{shi-etal-2024-replug,fan2025minirag,zhou2025openrag}.
RAG methods typically combine dense retrieval with generation, showing that retrieval can improve factual accuracy and reduce hallucination by grounding model outputs in external evidence \cite{lewis2020retrieval,izacard2023atlas,shi2026direct}.
Recent work further improves different components of the RAG pipeline, including retriever training, document reranking, context fusion, and retrieval-aware generation \cite{shi2026direct,jia-etal-2025-bridging,kang2026distilling,gao2025d,cao2025improving}.

Since most large language models are inaccessible to parameters and not trainable \cite{shi-etal-2024-replug}, recent studies also explored how to better align retrieval with black-box or frozen language models.
These approaches are especially useful when the generator is a powerful LLM that cannot be directly fine-tuned.
However, most existing RAG optimization methods focus on improving retrieval for a fixed generator, often assuming that the same retrieved evidence is suitable for any downstream model.

\textbf{Knowledge Distillation for LLMs.}
Knowledge distillation aims to transfer the capabilities of a large teacher model to a smaller student model, enabling more efficient inference while preserving strong generation performance \cite{kang2023knowledge}.
Conventional distillation methods train the student to match the teacher’s output distribution \cite{izacard2021distilling}. For language models, this idea has been extended to token-level and sequence-level generation tasks, where the student is trained to imitate teacher predictions, hidden representations, or generated responses \cite{chen-etal-2025-drag,kujanp2025efficient, muralidharan2024compact}. 
In recent LLM distillation, supervised fine-tuning on teacher-generated outputs has become a simple and effective approach, especially when the teacher model is only accessible through a black-box API \cite{lawton2025comparison,izacard2023atlas,izacard2021distilling,fan2025minirag}. 
Beyond supervised learning, recent work also incorporates reinforcement learning into distillation~\cite{kang2023knowledge,xiao-etal-2026-learning}, where reward signals derived from teacher feedback are used to improve student generation.

However, most LM distillation methods focus on the generator alone and assume that the input context is fixed. This assumption does not directly apply to RAG systems, where the quality of generation depends heavily on the retrieved documents \cite{shi-etal-2024-replug,jia-etal-2025-bridging,randl-etal-2026-quantifying}.
In this setting, distilling only the LM may transfer the teacher’s output behavior, but it does not ensure that the student receives context suitable for its own capacity and reasoning process.
Directly reusing or imitating the teacher retriever may overlook the mismatch between teacher-oriented retrieval and student-oriented generation.

\section{Problem Statement}
We consider a retrieval-augmented generation (RAG) framework that consists of a parametric language model and a neural retriever. Let $q \in \mathcal{Q}$ denote a query question, $a \in \mathcal{A}$ denote the ground-truth answer, $\theta$ denote the parameters of the language model (LM), and $\phi$ denote the parameters of the retriever.

\paragraph{RAG for LMs.}
Given a query $q$, the retriever defines a distribution over documents: $p_\phi (d| q),~d \in \mathcal{D}$, and generates a set of top-K documents that are selected: $\mathcal{D}_K(q;\phi) \coloneqq \{ d_1, \cdots, d_K \}$.
The language model generates answers based on both the query and the retrieved documents:
\begin{align*}
    p_\theta (y|q,\mathcal{D}_k),
\end{align*}
where $y$ denotes the generated responses. The final response is
\begin{align*}
    \hat{y} \sim p_\theta (\cdot|q,\mathcal{D}_k).
\end{align*}
The goal is to learn $(\theta,\phi)$ to minimize the generation loss:
\begin{align}
    \min_{\theta,\phi} \mathcal{L}_{\text{gen}}( p_\theta (\cdot|q,\mathcal{D}_k(q;\phi)),a).
\end{align}

However, in practice, optimizing both components, i.e., $\theta$ and $\phi$, jointly is challenging. The LLM is often inaccessible for fine-tuning, and the retrieval process is non-differentiable, thus unsuitable for direct gradient-based optimization. As a result, many existing approaches fix the LM and focus solely on improving the retriever, which neglects the strong dependency between retrieval quality and downstream generation performance \cite{izacard2023atlas,lawton2025comparison,cao2025improving}.

\paragraph{Distillation for LMs.}
Knowledge distillation (KD) enables smaller student models to learn from larger teacher models by matching softened output distributions.
We first consider the standard knowledge distillation setting without retrieval.
Let a teacher model with parameters $\theta_T$, usually a frozen LLM, and a student model with parameters $\theta_S$. The goal of distillation is to transfer the knowledge of the teacher into the student by encouraging the student to imitate the teacher's output behavior.
Given a query $q$, the teacher produces a distribution over outputs $p_{\theta_T}(\cdot|q) $, and the student is trained to match this distribution by minimizing a distillation loss:
\begin{align}
    \min_{\theta_S} \mathcal{L}_{\text{distill}} \left( p_{\theta_T}(\cdot|q), p_{\theta_S}(\cdot|q) \right).
\end{align}
The loss $\mathcal{L}_{\text{distill}}$ can take various forms. A common choice is the divergence between teacher and student output distributions (e.g., KL divergence and cross-entropy) to capture the behavior of the teacher model \cite{izacard2021distilling}. In practice, a simpler and widely adopted alternative is supervised fine-tuning using teacher-generated responses, which reduces to a cross-entropy loss on sampled trajectories \cite{muralidharan2024compact}.
Recent advances incorporate reinforcement learning into the distillation framework, where reward signals derived from teacher feedback enable effective policy distillation and lead to strong student performance \cite{liu2024deepseek}.

This formulation focuses purely on aligning the generative behavior of the student model with that of the teacher model, without considering any external retrieval mechanism. It implicitly assumes that all necessary knowledge is contained within the model parameters or the input query.

\paragraph{Distillation with Retrieval.}
We now extend the distillation framework to the RAG setting, where model outputs depend not only on the query but also on retrieved external knowledge.
In this case, both the teacher and the student are equipped with retrieval components, with parameters $\phi_T$ and $\phi_S$ respectively.
Given a query $q$, the teacher produces an output distribution conditioned on its retrieved documents:
\begin{align*}
    p_{\theta_T} (y | q, \mathcal{D}_K(q;\phi_T) ),
\end{align*}
while the student generates outputs based on its own retrieved context:
\begin{align*}
    p_{\theta_S} (y | q, \mathcal{D}_K(q;\phi_S) ).
\end{align*}
A common assumption is that the retriever is fixed and shared between teacher and student,i.e., $\phi_S = \phi_T$, reducing the problem to standard LM distillation with augmented inputs. This assumption ignores that retrieval quality affects the ability of the student.

A straightforward extension with retrieval is to additionally distill the retriever by matching the teacher’s retrieval behavior: for example, minimizing a divergence between $p_{\phi_T}(\cdot|q)$ and $p_{\phi_S}(\cdot|q)$. However, this kind of objective enforces imitation of the teacher’s retrieval policy without accounting for the student model’s capacity or its downstream generation objective. As a result, the retriever may not be optimal for the student, even if they are optimal for the teacher: $\phi_T \notin \arg\min_\phi \mathbb{E}[\mathcal{L}_{\text{gen}}(q, a|\theta_S, \phi)]$.

To address this mismatch, we can first formulate a joint distillation objective that aligns the end-to-end behavior of the student model and the teacher model:
\begin{align}
    \min_{\theta_S, \phi_S} \mathcal{L}_{\text{distill}} \left( p_{\theta_T} (\cdot | q, \mathcal{D}_K(q;\phi_T) ) , p_{\theta_S} (\cdot | q, \mathcal{D}_K(q;\phi_S) ) \right).
\end{align}
This formulation allows the retriever to adapt jointly with the student model, enabling the learned retrieval strategy to better match the representational capacity and generation behavior of the student model. Consequently, it provides a more faithful and effective transfer of knowledge from the teacher RAG. However, it may still be insufficient to fully align retrieval behavior, generation behavior, and their interaction. 

The key challenge is therefore to define a unified distillation objective for RAG that captures the interaction between retrieval and generation. 
Designing effective objectives that appropriately balance teacher imitation and task-driven optimization is critical to achieving efficient and robust knowledge transfer in RAG systems.

\section{Student-Aware Retrieval Distillation for RAG}

As both the student language model and the retriever are trainable, we consider optimization strategies that jointly or sequentially update $(\theta_S,\phi_S)$ to bridge the gap between teacher and student RAG systems.
Let $y^T = [y^T_1,\cdots,y^T_n]$ denote the teacher-generated responses, $a=[a_1,\cdots,a_m]$ denote the ground-truth answer.
Our design includes 4 terms:
\begin{align}
    \mathcal{L}_{\text{distill}}^{\text{gen}}(\theta_S) &= 
    \mathbb{E} \left[ -\frac{1}{|y^T|} \sum_{t =1 }^{|y^T| } \log p_{\mathbf{\theta}_S} \left( y_{t} | y_{<t} ,q , \mathcal{D}_k(q;\phi_T) \right) \right]  , 
    \\
    \mathcal{L}_{\text{ground}} (\theta_S,\phi_S) &=
    \mathbb{E} \left[ -\frac{1}{|a|} \sum_{t=1 }^{|a|} \log p_{\mathbf{\theta}_S} \left( a_t | a_{<t} ,q , \mathcal{D}_k(q;\phi_S) \right) \right], 
    \\
    \mathcal{L}_{\text{distill}}^{\text{joint}} (\theta_S,\phi_S) &=
    \mathbb{E} \left[ -\frac{1}{|y^T|} \sum_{t =1}^{|y^T|} \log p_{\mathbf{\theta}_S} \left( y_t | y_{<t} ,q , \mathcal{D}_k(q;\phi_S) \right) \right], 
    \\
    \mathcal{L}_{\text{distill}}^{ret} (\phi_S) &= \text{KL}(p_T(\mathcal{D} |q) || p_S(\mathcal{D}|q)).
\end{align}
These four terms capture aspects of distillation: (i) teacher imitation with context retrieved by $\phi_T$, (ii) ground-truth answers under retrieved context, (iii) alignment with teacher-generated trajectories under distilled retrieval, and (iv) direct distillation for the retriever.
Together, these objectives encourage the student RAG system not only to reproduce the teacher’s output behavior but also to learn retrieval strategies compatible with the student model’s representational capacity.
In particular, $\mathcal{L}_{\text{distill}}^{\text{gen}}$ provides supervision under retrieval from the teacher RAG system, while $\mathcal{L}_{\text{distill}}^{\text{joint}} $ bridges the gap between teacher and student by requiring the student LM to imitate the teacher using its own retrieved context.
Meanwhile, $\mathcal{L}_{\text{ground}}$ anchors optimization to the task objective and mitigates error propagation from imperfect teacher generations. Finally, $\mathcal{L}_{\text{distill}}^{ret}$ aims to transfer retrieval behavior from the teacher retriever to the student, ensuring that the retrieved context remains relevant and does not deviate significantly from the evidence by the teacher RAG system.

The proposed framework can be summarized into two tightly coupled components. The first component focuses on distillation, where the student LM and retriever are optimized to imitate the end-to-end behavior of the teacher RAG system through teacher-generated trajectories and retrieval supervision. The second component focuses on joint optimization, where the student LM and retriever are further adapted using task-driven objectives.
Unlike conventional distillation pipelines that assume a fixed retriever, our formulation explicitly models the interaction between retrieval and generation, enabling both the retriever and LM to adapt during fine-tuning with a small amount of data. This design allows the student retriever to learn retrieval strategies that are not only similar to the teacher retriever, but also better suited for the generation model.

\paragraph{Joint Fine-tuning}
In the joint fine-tuning strategy, all components are optimized simultaneously by directly minimizing the full objective:
\begin{align}
    \min_{\theta_S,\phi_S} \mathcal{L} =& \mathcal{L}_{\text{distill}}^{\text{gen}}(\theta_S) + \alpha  \mathcal{L}_{\text{distill}}^{\text{joint}} (\theta_S,\phi_S)
    + \beta \mathcal{L}_{\text{ground}} (\theta_S,\phi_S) +\lambda \mathcal{L}_{\text{distill}}^{\text{ret}} (\phi_S).
\end{align}
This objective jointly updates the student LM and retriever under both teacher-guided and task-driven supervision. The teacher-context distillation term, $\mathcal{L}_{\text{distill}}^{\text{gen}}$, provides the teacher-imitation signal using the context retrieved by the teacher retriever: since the context is generated by $\phi_T$, the student LM acquires the teacher’s reasoning behavior before relying entirely on its own retrieved documents.
The joint distillation and grounding terms, $\mathcal{L}_{\text{distill}}^{\text{joint}}$ and $\mathcal{L}_{\text{ground}}$, require the student to generate high-quality responses using its own retrieved context.
Meanwhile, the retrieval distillation term, $\mathcal{L}_{\text{distill}}^{\text{ret}}$, constrains the student retriever to inherit the teacher’s retrieval behavior, preventing the retrieved evidence from deviating substantially from the teacher RAG system.
The detailed procedure is shown in Algorithm~\ref{alg:stage3-joint}. We start from a student LM $\theta_S$ and retriever $\phi_S$. At each iteration, the current retriever is used to retrieve the top-K documents $\mathcal{D}_K$ from the corpus index. The four loss terms are then computed using the teacher response $y_i^T$ and the ground-truth answer $a_i$. The student LM and retriever are updated jointly by taking gradient steps on the combined objective.
A practical issue in joint retriever fine-tuning is that updating $\phi_S$ changes the document embeddings used for retrieval. Therefore, the corpus index must be refreshed periodically to remain consistent with the current retriever. In Algorithm~\ref{alg:stage3-joint}, this is controlled by the refresh interval $R$: the corpus is re-encoded using the updated student retriever every $R$ iterations. This step is necessary for retrieval-aware optimization, but it also introduces additional computational overhead, which we will further discuss in Section~\ref{sec:experiments}.

Through the joint optimization, the retriever learns to provide context that is most useful for the evolving student model, while the LM continuously adapts to the retrieved information. 
This enables retrieval and generation to adapt simultaneously during fine-tuning.
However, joint optimization may introduce instability due to the strong coupling between $\theta_S$ and $\phi_S$. To mitigate this issue, we initialize both components with warm-start models via few-sample distillation, which provides stable initial generation and retrieval behavior at an early stage.

\section{Experiments} \label{sec:experiments}

\subsection{Experimental Setup}
\textbf{Datasets.} 
We evaluate the proposed framework on four commonly used question-answering datasets: HotPotQA, PopQA, and RetrievalQA \cite{zhang2024retrievalqa,popqa,yang-etal-2018-hotpotqa}.
These datasets cover different types of knowledge-intensive reasoning and retrieval requirements.
HotPotQA emphasizes multi-hop reasoning over multiple supporting documents, 
PopQA focuses on factual knowledge questions involving long-tail entities.
In the main experiments, we fine-tune the student RAG system on HotPotQA and PopQA, respectively. RetrievalQA is used only as a benchmark to evaluate the generality of the trained student RAG systems across mixed QA sources \cite{zhang2024retrievalqa}.
We use the notation RetrievalQA (H) to denote evaluation on RetrievalQA using a model trained on HotPotQA, and RetrievalQA (P) to denote evaluation using a model trained on PopQA.
This diverse set of datasets allows us to examine whether the proposed student-aware RAG distillation framework is effective across different retrieval and generation settings.

\textbf{Base Models.} 
Unless otherwise specified, we use Qwen2.5-1.5B as the student language model and bge-small-en-v1.5 as the retriever \cite{qwen25}. 
The student model is selected to represent a compact language model suitable for efficient deployment, while the retriever provides a lightweight retrieval backbone. 
For the teacher model, we use GPT-4o-mini in a black-box setting, where only generated outputs and retrieval-related feedback are available \cite{shi-etal-2024-replug}. This setting reflects a practical scenario in which powerful LLMs can be queried but cannot be directly fine-tuned.

\textbf{Baselines}
Since existing work has not, to the best of our knowledge, specifically studied the same setting of jointly distilling both the generator and retriever for student-aware RAG, we compare against two representative baseline settings:
\begin{itemize}
    \item The first baseline follows a black-box LLM RAG setting inspired by REPLUG-style retrieval optimization \cite{shi-etal-2024-replug}. In this setting, GPT-4o-mini is used as the generator \cite{hurst2024gpt,achiam2023gpt}, while the retriever ranks candidate documents according to their contribution to the black-box LLM’s generation likelihood or scoring signal \cite{shi-etal-2024-replug}. This baseline represents a teacher-oriented RAG system, where retrieval is optimized for a strong LLM rather than for the student model.
    \item The second baseline is a pure distillation setting. Here, the student models, both the generator and the retriever, are trained with supervised learning on teacher-generated responses. It captures a standard distillation pipeline in which the student learns to imitate teacher outputs, but the interaction between the student LM and the retriever is not jointly optimized. We refer to this baseline as \textbf{Pure Distillation (PD)}.
    \item The third baseline is the base student model with RAG, where Qwen2.5-1.5B is combined with the retriever but is not fine-tuned with the proposed distillation objectives. This baseline measures the benefit of distillation and student-aware retrieval fine-tuning over simply applying a pre-trained SLM in a RAG pipeline.
\end{itemize}
Our proposed method differs from the second baseline, PD, by explicitly optimizing the student LM and retriever under a joint retrieval-generation objective. In particular, the retriever is not only encouraged to inherit teacher-relevant evidence selection behavior, but is also adapted to provide context that is useful for the student model’s own generation process. This allows us to evaluate whether student-aware retrieval refinement improves over both teacher-oriented retrieval and generator-only distillation.

\textbf{Metrics.}
We evaluate answer quality using standard question-answering metrics, including Exact Match (EM), F1 score, Precision, and Recall.
These metrics allow us to assess both strict answer accuracy and more flexible overlap between predicted and reference answers. 
In addition, for Pure Distillation and our proposed method, we report perplexity to measure the student model’s generation quality under the corresponding training objectives.

\subsection{Results}
Overall, joint optimization improves the performance of the student RAG system across datasets, showing that even a compact student model can approach or surpass the black-box teacher RAG system when trained on task-specific contexts.
In particular, the proposed joint optimization consistently improves over the Pure Distillation (PD) baseline on PopQA and HotPotQA, suggesting that explicitly modeling the interaction between retrieval and generation is beneficial for student-aware RAG distillation.

\begin{table*}[th]
\centering
\caption{Exact Match (EM) across datasets and training settings. RetrievalQA (H) and RetrievalQA (P) report performance on RetrievalQA for models trained on HotPotQA and PopQA.}
\begin{tabular}{lcccc}
\toprule
 & \textbf{Teacher} & \textbf{PD} & \textbf{Joint-opt} & \textbf{Base model with RAG}\\
\midrule
RetrievalQA (H) & 0.2952 & 0.3138 & 0.358 & 0.0316\\
RetrievalQA (P) & 0.2952 & 0.2668 & 0.3566 & 0.0316\\
PopQA & 0.62 & 0.63 & 0.72 & 0.0685\\
HotPotQA & 0.3 & 0.262 & 0.414 & 0.08\\
\bottomrule
\end{tabular}
\label{tab:EM}
\end{table*}


\begin{table*}[th]
\centering
\caption{F1 score across datasets and training settings. RetrievalQA (H) and RetrievalQA (P) report performance on RetrievalQA for models trained on HotPotQA and PopQA.}
\begin{tabular}{lccccc}
\toprule
 & \textbf{Teacher} & \textbf{PD} & \textbf{Joint-opt} & \textbf{Base model with RAG}\\
\midrule
RetrievalQA (H) & 0.44 & 0.434 & 0.4739  & 0.1416\\ 
RetrievalQA (P) & 0.44 & 0.4116 & 0.4889  & 0.1416\\
PopQA & 0.77 & 0.77 & 0.84 & 0.3512\\
HotPotQA & 0.4599 & 0.388 & 0.564 & 0.1823 \\
\bottomrule
\end{tabular}
\label{tab:F1}
\end{table*}

On PopQA, joint optimization provides a clearer improvement, as shown as Table~\ref{tab:EM} and Table~\ref{tab:F1}. Since PopQA focuses on factual knowledge involving long-tail entities, these results suggest that adapting the retriever to the student model can help the student access more useful evidence and better exploit retrieved context.

\begin{table*}[th]
\centering
\caption{Precision across datasets and training settings. RetrievalQA (H) and RetrievalQA (P) report performance on RetrievalQA for models trained on HotPotQA and PopQA.}
\begin{tabular}{lcccc}
\toprule
 & \textbf{Teacher} & \textbf{PD} & \textbf{Joint-opt} & \textbf{Base model with RAG}\\
\midrule
RetrievalQA (H)& 0.3954 & 0.405 & 0.4484 & 0.1516\\
RetrievalQA (P)& 0.3954 & 0.3749 & 0.4584 & 0.1516\\
PopQA & 0.72 & 0.716 & 0.8 & 0.2537\\
HotPotQA & 0.4146 & 0.3576 & 0.5293 & 0.1427\\
\bottomrule
\end{tabular}
\label{tab:Precision}
\end{table*}

The improvement is most significant on HotPotQA, shown in Table~\ref{tab:EM}, as the task requires multi-hop reasoning over multiple pieces of evidence.
These results support our motivation that retrieval and generation should not be optimized independently. For reasoning-intensive tasks, the retrieved context must be not only relevant in general, but also suitable for the student model’s reasoning and answer generation process.
For HotPotQA, the retrieved context must not only be generally relevant, but also useful for supporting the student model’s multi-hop reasoning process.

We further evaluate generality on RetrievalQA, which is not used during training. Both models trained on HotPotQA and PopQA generalize well to RetrievalQA.
RetrievalQA shares the same retrieval corpus as HotPotQA and also includes questions sourced from PopQA.
These results, Table~\ref{tab:EM} to \ref{tab:recall}, suggest that the proposed framework does not merely memorize the training dataset, but can improve the student RAG system’s general retrieval-generation ability.

Compared with the base model with RAG, the proposed method provides large improvements across all datasets. This confirms that simply combining a pre-trained SLM with a retriever is insufficient. Instead, the student model must be explicitly adapted to use retrieved evidence, and the retriever should be tuned to provide context suitable for the student LM.

We further report perplexity for PD and Joint-opt in Table~\ref{tab:perplexity}. On both PopQA and HotPotQA, joint optimization reduces perplexity, which indicates retrieval-aware objective improves the student model’s likelihood of the target responses. By providing additional evidence, joint retrieval-generation fine-tuning benefits the student model beyond surface-level QA metrics.


\begin{table*}[th]
\centering
\caption{Recall across datasets and training settings. RetrievalQA (H) and RetrievalQA (P) report performance on RetrievalQA for models trained on HotPotQA and PopQA.}
\begin{tabular}{lcccc}
\toprule
 & \textbf{Teacher} & \textbf{PD} & \textbf{Joint-opt} & \textbf{Base model with RAG}\\
\midrule
RetrievalQA (H)& 0.68 & 0.6088 & 0.6073 & 0.5585\\
RetrievalQA (P)& 0.68 & 0.6142 & 0.6243 & 0.5585\\
PopQA & 0.98 & 0.96 & 0.98 & 0.7592\\
HotPotQA & 0.7512 & 0.601 & 0.766 & 0.4696\\
\bottomrule
\end{tabular}
\label{tab:recall}
\end{table*}

\begin{table*}[th]
\centering
\caption{Perplexity across datasets and training settings. RetrievalQA (H) and RetrievalQA (P) report performance on RetrievalQA for models trained on HotPotQA and PopQA.}
\begin{tabular}{lcc}
\toprule
  & \textbf{PD} & \textbf{Joint-opt} \\ 
\midrule
RetrievalQA (H)  & 965.34 & 565.09 \\
RetrievalQA (P)  & 885.92 & 468.23 \\
PopQA  & 52.77 & 26.52 \\
HotPotQA  & 58.83 & 16.84 \\
\bottomrule
\end{tabular}
\label{tab:perplexity}
\end{table*}

Table \ref{tab:perplexity} reports the perplexity of PD and the proposed joint optimization method across datasets and training settings. Compared with the metrics in Tables \ref{tab:EM}–\ref{tab:recall}, perplexity shows a clearer improvement from the proposed method. These results suggest that the proposed retrieval-aware objective improves the student model’s likelihood of target responses, even when the improvement in EM or F1 is less obvious.
We also observe that the perplexity values on RetrievalQA are substantially higher than those on PopQA and HotPotQA. One possible reason is that RetrievalQA contains questions from multiple sources with different answer styles, and perplexity can be especially sensitive when answers are short. 
Therefore, the high perplexity on RetrievalQA may indicate potential generalization challenges, although other metrics show that the model still maintains strong answer-level performance.

Finally, we observe that the major computational bottleneck is not the LoRA-based fine-tuning of the LM or retriever, but the cost of re-encoding the corpus and refreshing the retrieval index as the retriever changes. This retrieval corpus becomes significant especially for datasets with large-scale or long evidence collections, such as HotPotQA.
This suggests a limitation of dense retriever fine-tuning in RAG distillation. 


\subsection{Ablation Study}
We conduct ablation studies to better understand the contribution of each component in the proposed objective. Specifically, we evaluate variants by removing one term at a time from the full joint objective. We consider 4 main ablation settings: 
\begin{itemize}
    \item Removing direct teacher-response supervision $\mathcal{L}_{\text{distill}}^{\text{gen}}(\theta_S)$
    \item Removing the grounding loss $\mathcal{L}_{\text{ground}} (\theta_S,\phi_S)$
    \item Removing the joint distillation loss $\mathcal{L}_{\text{distill}}^{\text{joint}} (\theta_S,\phi_S)  $
    \item Removing the retrieval distillation loss $\mathcal{L}_{\text{distill}}^{\text{ret}} (\phi_S)$
\end{itemize}

These ablations allow us to examine whether the performance gain comes mainly from teacher imitation, ground-truth supervision, retrieval distillation, or their combination.

On HotPotQA, shown as Table~\ref{tab:ablation_hotpotqa}, removing the grounding loss, i.e., $\beta=0$, leads to the most significant degradation.
This suggests that ground-truth supervision is particularly important for multi-hop reasoning tasks, where teacher-generated trajectories may not always exactly match the gold answer and the model needs explicit task-level grounding.
Meanwhile, removing the joint distillation term or retrieval distillation term does not significantly hurt HotPotQA performance in the current results.
This indicates that, under the current setting, the grounding loss may already provide a strong generation-aware signal for retrieval and answer prediction. 
However, this does not necessarily imply that $\mathcal{L}_{\text{distill}}^{\text{joint}} (\theta_S,\phi_S)$ and $\mathcal{L}_{\text{distill}}^{\text{ret}} (\phi_S)$ are unnecessary. In Table~\ref{tab:recall}, Joint-opt achieves higher Recall scores across 3 datasets, indicating better retrieval performance.

On PopQA, shown as Table~\ref{tab:ablation_popqa}, we observe a similar pattern. Since PopQA primarily evaluates factual knowledge over entities, gold-answer supervision helps prevent the student from overfitting to teacher outputs that may be plausible but not exactly aligned with the reference answer.


\begin{table*}[ht]
\centering
\caption{Ablation study. Testing with 2000 random questions required retrieving documents in the PopQA dataset.}
\begin{tabular}{lcccc}
\toprule
 & \textbf{EM} & \textbf{F1} & \textbf{Precision} & \textbf{Recall} \\
\midrule
w/o $\mathcal{L}_{\text{distill}}^{\text{gen}}(\theta_S)$ & 0.725 & 0.8274 & 0.792 & 0.971\\
w/o $\mathcal{L}_{\text{distill}}^{\text{joint}} (\theta_S,\phi_S)$ & 0.7155 & 0.8236 & 0.7862 & 0.9819\\
w/o $\mathcal{L}_{\text{ground}} (\theta_S,\phi_S)$ & 0.6615 & 0.7832 & 0.7414 & 0.9612\\
w/o $\mathcal{L}_{\text{distill}}^{\text{ret}} (\phi_S)$ & 0.715 & 0.8241 & 0.7864 & 0.9821\\
\bottomrule
\end{tabular}
\label{tab:ablation_popqa}
\end{table*}

\begin{table*}[ht]
\centering
\caption{Ablation study. Testing with 2000 random questions required retrieving documents from the HotPotQA dataset.}
\begin{tabular}{lcccc}
\toprule
 & \textbf{EM} & \textbf{F1} & \textbf{Precision} & \textbf{Recall} \\
\midrule
w/o $\mathcal{L}_{\text{distill}}^{\text{gen}}(\theta_S)$ & 0.42 & 0.58 & 0.543 & 0.7695\\
w/o $\mathcal{L}_{\text{distill}}^{\text{joint}} (\theta_S,\phi_S)$ & 0.4305 & 0.5855 & 0.5475 & 0.7824\\
w/o $\mathcal{L}_{\text{ground}} (\theta_S,\phi_S)$ & 0.262 & 0.4068 & 0.3687 & 0.6498\\
w/o $\mathcal{L}_{\text{distill}}^{\text{ret}} (\phi_S)$ & 0.4145 & 0.58 & 0.5396 & 0.6498\\
\bottomrule
\end{tabular}
\label{tab:ablation_hotpotqa}
\end{table*}

The results of Table~\ref{tab:ablation_popqa} and Table~\ref{tab:ablation_hotpotqa} suggest that the main improvement from either pure distillation or joint optimization is robust across several variants, but the complete objective provides the best overall balance across EM, F1, and precision. In particular, the full objective achieves the highest F1 and precision among the tested PopQA settings, indicating that combining teacher-guided generation, grounding, and retrieval-level supervision can improve the quality of generated answers beyond exact-match accuracy.

Overall, the ablation results suggest that $\mathcal{L}_{\text{ground}} (\theta_S,\phi_S)$ is the most critical component.
The current results also indicate that the relative importance of these terms may vary across datasets, which motivates further investigation of loss weighting and dataset-specific retrieval difficulty.

\section{Conclusion}

In this paper, we studied student-aware retrieval distillation for RAG, where both the student language model and retriever are trainable. We showed that a retriever optimized for a large teacher model may not be optimal for a smaller student model, motivating joint optimization of retrieval and generation.
We proposed a unified distillation objective combining teacher-response distillation, ground-truth supervision, joint retrieval-generation distillation, and retrieval-level distillation.
Experiments on PopQA and HotPotQA show that the proposed method improves over PD and the base student RAG model. Generality evaluation on RetrievalQA further suggests that the learned student RAG system can transfer to mixed-source QA. 
Our results also show that repeatedly re-encoding the corpus and refreshing the retrieval index can result in high costs, which remains a limitation to address in future work.

\bibliographystyle{tmlr}
\bibliography{main.bib}

\begin{appendices}
    \section{Method pipeline}

\begin{algorithm}[ht] 
    \caption{Pure Distillation for generation}
    \begin{algorithmic}[1]
    \STATE \textbf{Input:} (Warm-started) student LM $\theta_S$, (warm-started) student retriever $\phi_S$; 
    teacher retriever $\phi^T$, training data $\{(q_i, a_i, y^T_i)\}_{i=1}^{N}$  
    learning rates $\eta_\theta, \eta_\phi$; hyperparameter $\lambda$; index refresh interval $R$ 
     \STATE Initialize corpus index with $\phi_S$
    \FOR{iterations $i = 1, \ldots, N$}
        
        \IF{$i > 0$ and $i \bmod R = 0$}
            \STATE Re-encode corpus for documents $\mathcal{D}$ with current $\phi_S$
        \ENDIF
        \STATE $D_K(q_i; \phi_S) \gets \text{Top-}K$ documents from index
        \STATE $\mathcal{L} \gets \mathcal{L}_{\text{distill}}^{\text{gen}} + \lambda\, \mathcal{L}_{\text{distill}}^{\text{ret}}$
        \STATE Update $\theta_S \gets \theta_S - \eta_\theta \nabla_{\theta_S} \mathcal{L}_{\text{distill}}^{\text{gen}} $
        \STATE Update $\phi_S \gets \phi_S - \eta_\phi \nabla_{\phi_S} \mathcal{L}_{\text{distill}}^{\text{ret}}$

    \ENDFOR
    
    \STATE Return: Student LM $\theta_S$, student retriever $\phi_S$
    \end{algorithmic}
    
    \label{alg:pure_distillation}
\end{algorithm}

\begin{algorithm}[ht] 
    \caption{Joint fine-tuning for generation and retrieval}
    \begin{algorithmic}[1]
    \STATE \textbf{Require:} (Warm-started) student LM $\theta_S$, (warm-started) student retriever $\phi_S$, 
    teacher retriever $\phi^T$, training data $\{(q_i, a_i, y^T_i)\}_{i=1}^{N}$  
    \STATE \textbf{Require:} hyperparameter $\alpha, \beta, \lambda$; learning rates $\eta_\theta, \eta_\phi$; index refresh interval $R$ 
 
    \STATE Initialize corpus index with $\phi_S$
    \FOR{iterations $i = 1, \ldots, N$}
        
        \IF{$i > 0$ and $i \bmod R = 0$}
            \STATE Re-encode corpus for documents $\mathcal{D}$ with current $\phi_S$
        \ENDIF
        \STATE $D_K(q_i; \phi_S) \gets \text{Top-}K$ documents from index
        \STATE Compute $\mathcal{L}_{\text{distill}}^{\text{gen}}, \mathcal{L}_{\text{distill}}^{\text{joint}}, \mathcal{L}_{\text{distill}}^{\text{ret}}, \mathcal{L}_{\text{ground}}$
                
 
 
        \STATE $\mathcal{L} \gets \mathcal{L}_{\text{distill}}^{\text{gen}} + \alpha\, \mathcal{L}_{\text{distill}}^{\text{joint}} + \beta\, \mathcal{L}_{\text{ground}} + \lambda\, \mathcal{L}_{\text{distill}}^{\text{ret}}$
        \STATE Update $\theta_S \gets \theta_S - \eta_\theta \nabla_{\theta_S} \mathcal{L}$
        \STATE Update $\phi_S \gets \phi_S - \eta_\phi \nabla_{\phi_S} \mathcal{L}$
    \ENDFOR
 
    \STATE Return: Student LM $\theta_S$, student retriever $\phi_S$
    \end{algorithmic}
    \label{alg:stage3-joint}
\end{algorithm}

\section{Implementation details}

\paragraph{Prompt} In experiments, we use the following prompt for the generative model to generate an answer given a question and concatenated context documents.

\begin{table}[h]
\centering
\caption{Prompts for QA datasets.}
\label{tab:qa_prompt}
\begin{tabular}{p{0.95\linewidth}}
\toprule
\textbf{System Prompt:} 
You are an expert problem-solving agent with access to retrieved documents. 
Use the provided context to answer the question. You may reason step-by-step.

\vspace{0.3em}
Format each reasoning as:

\vspace{0.3em}
\textbf{Thought:} \texttt{<your reasoning>}

\vspace{0.3em}
Repeat Thought as many times as needed, then finish with:

\vspace{0.3em}
\textbf{Final Answer:} \texttt{<concise answer to the original question>} \\
\bottomrule
\end{tabular}
\end{table}

\section{Additional Results}

\begin{figure*} [th]
    \centering
    \includegraphics[width=0.8\linewidth]{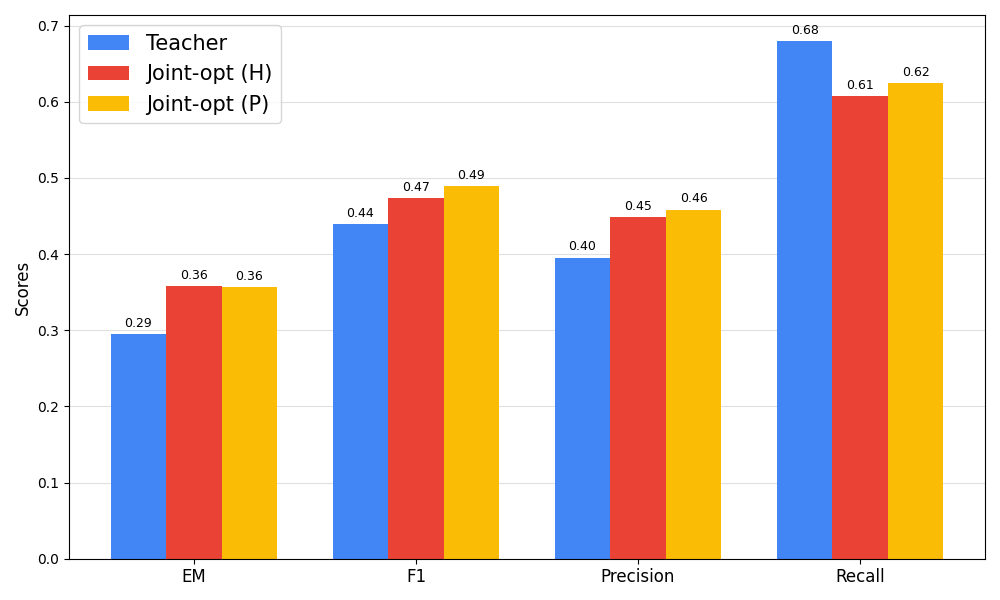}
    \caption{RetrievalQA results across evaluation metrics. (H) and (P) report performance on RetrievalQA for models trained on HotPotQA and PopQA.}
    \label{fig:bar_chart_retreieval}
\end{figure*}

\begin{figure*} [th]
    \centering
    \includegraphics[width=0.8\linewidth]{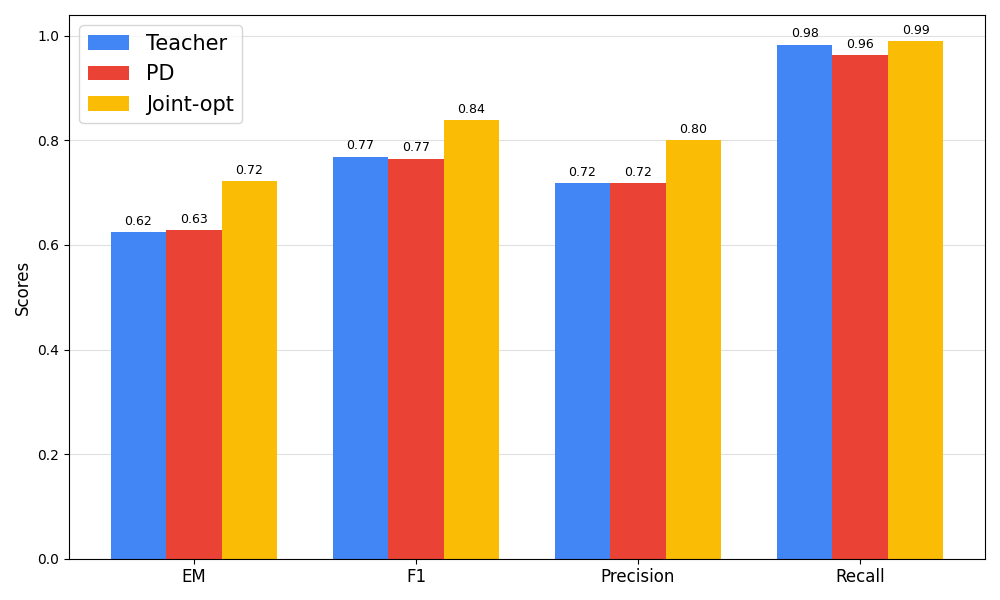}
    \caption{PopQA results across evaluation metrics. Joint optimization achieves consistent improvements over PD.}
    \label{fig:bar_popQA}
\end{figure*}

\begin{figure*} [th]
    \centering
    \includegraphics[width=0.8\linewidth]{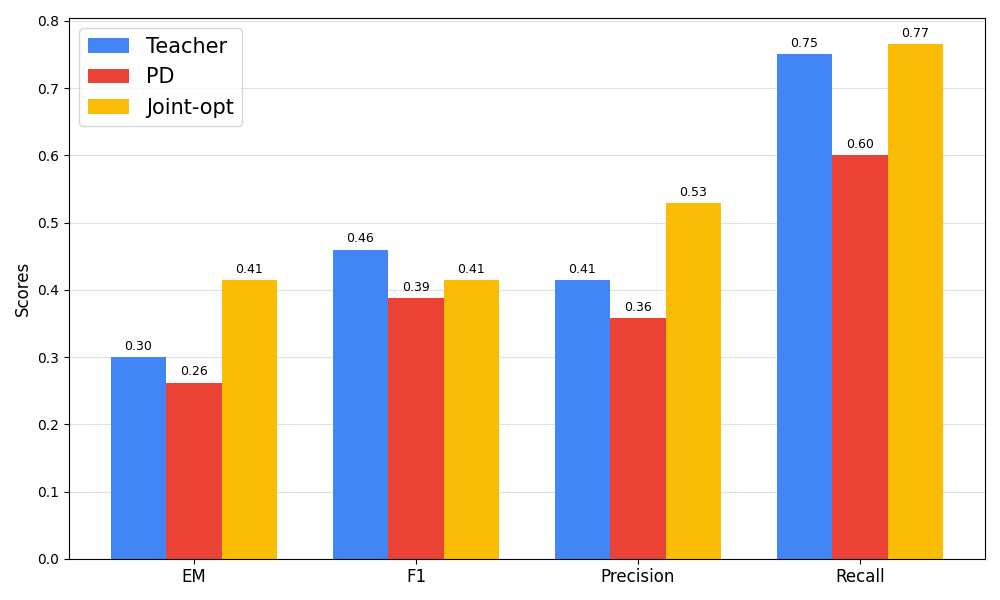}
    \caption{HotPotQA results across evaluation metrics. Joint optimization achieves consistent improvements over PD.}
    \label{fig:bar_hotpotQA}
\end{figure*}

\begin{table*}[th]
\centering
\caption{RetrievalQA: EM by Data Source.}
\begin{tabular}{lccc}
\toprule
 & \textbf{Base model with RAG} & \textbf{Model trained on HotPotQA} & \textbf{Model trained on PopQA}  \\
\midrule
freshqa    & 0 & 0.0741 & 0.1852  \\
popqa      & 0.0229 & 0.4042 & 0.3682  \\
realtimeqa & 0.0904 & 0.2926 & 0.3883  \\
toolqa     & 0.0267 & 0.2667 & 0.1333  \\
triviaqa   & 0.0367 & 0.3185 & 0.3586 \\
\bottomrule
\end{tabular}
\label{tab:EM by data}
\end{table*}

\begin{table*}[th]
\centering
\caption{RetrievalQA: F1 by Data Source.}
\begin{tabular}{lccc}
\toprule
 & \textbf{Base model with RAG} & \textbf{Model trained on HotPotQA} & \textbf{Model trained on PopQA} \\
\midrule
freshqa    & 0.0872 & 0.1984 & 0.2581  \\
popqa      & 0.2095 & 0.5253 & 0.5199  \\
realtimeqa & 0.1857 & 0.4072 & 0.5174  \\
toolqa     & 0.1335 & 0.3770 & 0.3862  \\
triviaqa   & 0.2024 & 0.4226 & 0.4511  \\
\bottomrule
\end{tabular}
\label{tab:F1 by data}
\end{table*}

\begin{table*}[th]
\centering
\caption{RetrievalQA: Precision by Data Source.}
\begin{tabular}{lccc}
\toprule
 & \textbf{Base model with RAG} & \textbf{Model trained on HotPotQA} & \textbf{Model trained on PopQA} \\
\midrule
freshqa    & 0.0537 & 0.1742 & 0.2474  \\
popqa      & 0.1429 & 0.5004 & 0.4853  \\
realtimeqa & 0.0535 & 0.3781 & 0.4935  \\
toolqa     & 0.0899 & 0.3493 & 0.3140  \\
triviaqa   & 0.1466 & 0.3968 & 0.4289  \\
\bottomrule
\end{tabular}
\label{tab:precision by data}
\end{table*}

\begin{table*}[t]
\centering
\caption{RetrievalQA: Recall by Data Source.}
\begin{tabular}{lccc}
\toprule
 & \textbf{Base model with RAG} & \textbf{Model trained on HotPotQA} & \textbf{Model trained on PopQA}  \\
\midrule
freshqa    & 0.3117 & 0.3333 & 0.3086  \\
popqa      & 0.5848 & 0.6518 & 0.6764  \\
realtimeqa & 0.4873 & 0.6256 & 0.6230  \\
toolqa     & 0.4167 & 0.5156 & 0.6233  \\
triviaqa   & 0.5542 & 0.5497 & 0.5525  \\
\bottomrule
\end{tabular}
\label{tab:recall by data}
\end{table*}

\paragraph{Generality across RetrievalQA data sources.}
We will further evaluate the generality of the proposed method by analyzing RetrievalQA results across data sources including FreshQA, PopQA, RealtimeQA, ToolQA, and TriviaQA. This analysis can help determine whether student-aware retrieval distillation improves uniformly across different types of QA tasks, or whether the gain is concentrated in specific subsets with stronger retrieval dependence. The results are shown in Tables \ref{tab:EM by data}, \ref{tab:F1 by data}, \ref{tab:precision by data}, and \ref{tab:recall by data}.
An interesting observation is that the model trained on HotPotQA achieves better performance on the PopQA subset of RetrievalQA than the model trained on PopQA. One possible reason is that RetrievalQA shares its retrieval corpus with HotPotQA, so training on HotPotQA may improve the model’s ability to retrieve evidence from the same corpus. In addition, the PopQA subset in RetrievalQA differs from the original PopQA in formatting or retrieval difficulty.



\end{appendices}

\end{document}